\pdfoutput=1
\documentclass[runningheads]{llncs}

\def\anonymous{1}

\usepackage[T1]{fontenc}
\usepackage{amsfonts, amsmath, amssymb}
\usepackage{graphicx}
\usepackage[hidelinks]{hyperref}
\usepackage{color}
\usepackage{bm}
\usepackage{cleveref}
\usepackage{booktabs}
\usepackage{wrapfig}

\let\pd\partial
\newcommand{\dif}{\mathrm{d}}
\newcommand{\cA}{\mathcal{A}}
\newcommand{\cG}{\mathcal{G}}
\newcommand{\cN}{\mathcal{N}}
\newcommand{\bbR}{\mathbb{R}}
\newcommand{\bbE}{\mathbb{E}}

\newcommand{\SE}{\operatorname{SE}}

\newcommand{\SO}{\operatorname{SO}}

\DeclareMathOperator{\diag}{diag}
\DeclareMathOperator{\sinc}{sinc}
\DeclareMathOperator*{\argmax}{arg\,max}
\DeclareMathOperator*{\argmin}{arg\,min}

\newsavebox{\mnisttab}

\begin{document}

\title{Gaussian Mixture Models on SE(2): A Method for Sparsifying Position-Orientation Data}
\titlerunning{Gaussian Mixture Models on SE(2)}

\if\anonymous1
\author{Gautam Pai\inst{1} \and
Gijs Bellaard\inst{3} \and
Leanne Vis \inst{3} \and
Remco Duits\inst{2,3}}
\authorrunning{G. Pai et al.}
\institute{Mathematics of Imaging \& AI Group, Department of Applied Mathematics, University of Twente (UT), \email{g.pai@utwente.nl}
\and Eindhoven Artificial Intelligence Systems Institute (EAISI) \and Centre for Analysis, Scientific Computing \& Applications - Eindhoven University of Technology (TU/e) \email{\{g.bellaard,l.vis,r.duits\}@tue.nl}
}
\else
\author{Anonymous}
\institute{Anonymous Institute}
\authorrunning{Anonymous}
\fi

\maketitle

\begin{abstract}
    The roto-translation group $\SE(2)$ provides a natural domain for representing image data with position and orientation information, enabling orientation-aware processing of features such as lines, edges, crossings, and bifurcations. It is therefore desirable to identify and group such directional substructures with a representation that is computationally efficient, compact, and interpretable for downstream applications. In this paper, we present an expectation-maximization (EM) algorithm for fitting Gaussian mixture models on $\SE(2)$. EM based on exact Riemannian Gaussians on $\SE(2)$ is computationally prohibitive. We therefore introduce the \textit{half-angle Gaussian} as an efficient and analytically tractable substitute, whose normalization constant is expressed directly in terms of the covariance. Furthermore, we derive interpretable first-order optimality conditions for its mean --- the \textit{half-angle mean} --- which admits numerical, and in some cases analytical, solutions. Our formulation avoids the expensive Fr\'echet mean estimation from the exact Riemannian setting and instead relies on a refinement procedure from the \textit{bi-invariant mean} on $\SE(2)$ that serves as a good initial approximation. We demonstrate promising results for grouping and sparsifying lifted image data, including effective separation of crossing structures that are difficult to resolve with purely Euclidean methods.
    \keywords{Gaussian mixture models \and SE(2) \and Lie group statistics \and orientation lifting \and EM algorithm \and equivariant image analysis.}
\end{abstract}

\section{Introduction}
\begin{figure}[t]
    \centering
    \includegraphics[width=\textwidth]{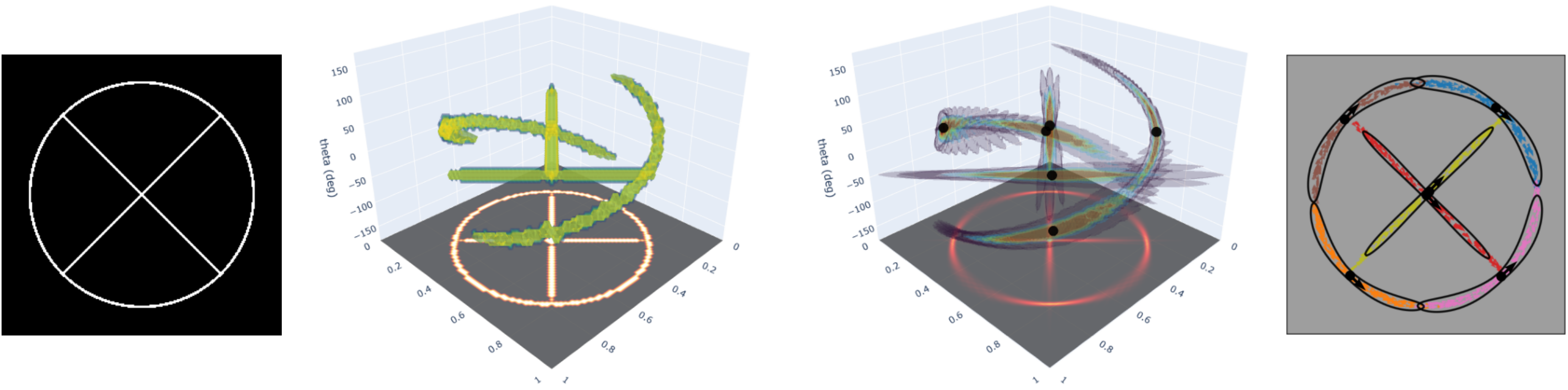}\\[0.5em]
    \includegraphics[width=\textwidth]{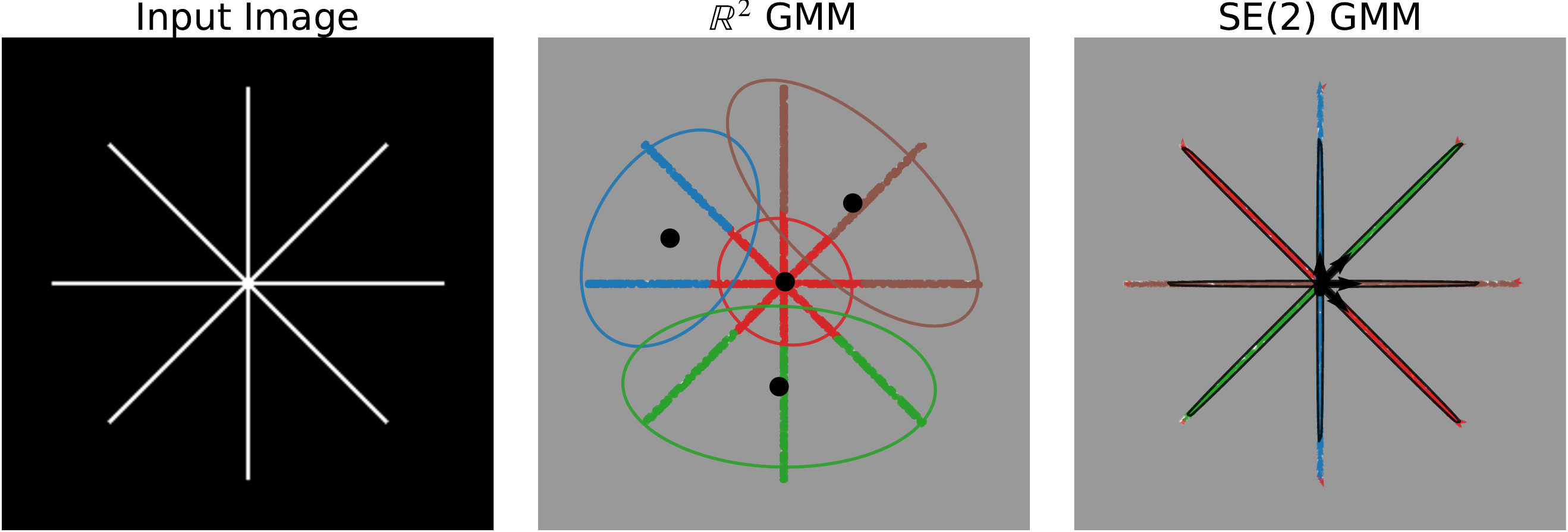}
    \caption{%
        \textbf{Gaussian Mixture Models in position-orientation space.}
        \textbf{Top:} Lifting an image to position-orientation space $(x,y,\theta)\in\mathrm{SE}(2)$ resolves structures that overlap in $(x,y)$ by their distinct orientations. An SE(2) GMM fitted to this volume assigns each component to a distinct curve segment (right), with anisotropic covariances aligned to the forward, transverse, and angular directions.
        \textbf{Bottom:} Unlike the $\mathbb{R}^2$ GMM, which conflates crossing strokes into broad overlapping components, the SE(2) GMM recovers one clean orientation-aligned component per line segment.
    }
    \label{fig:teaser}
\end{figure}

Images of structured scenes — vessel networks in medical imaging, fiber architectures in diffusion MRI, or handwritten strokes in document analysis — are characterized not only by the positions of their features but also by their local orientations. A line crossing, a bifurcation, or a curved edge carries inherently directional information that Euclidean representations are ill-equipped to capture in a principled way. This observation has motivated a variety of different methods in geometric image analysis that \emph{lift} image data from the spatial domain $\mathbb{R}^2$ into the joint position-orientation space, most naturally modeled by
\emph{orientation scores} through an orientation score transform \cite{duits2005perceptual,bekkers2017retinal} (depicted in \Cref{fig:teaser}). The Lie group of roto-translations $\SE(2): = \mathbb{R}^2 \rtimes \text{SO}(2)$ acts naturally on this space of positions and orientations, which is also its principal homogeneous space.
A key advantage is that structures which overlap and are therefore indistinguishable in the image plane can become well-separated in the lifted representation \cite{boscain2018highly,bekkers2017retinal,smets2023pde}. Furthermore, $\SE(2)$ is naturally equipped with anisotropic and sub-Riemannian metric structures that align with the geometry of elongated, oriented features. These metrics privilege motion along the direction of orientation over transverse motion, inducing a notion of line connectivity that validates the neurogeometric model of human visual perception \cite{citti2006cortical,petitot1999}.
Lifted representations, however, come at a cost: orientation scores turn a two-dimensional image into a three-dimensional position-orientation volume, multiplying memory and compute, particularly at fine angular resolution. We approach these issues through statistical modeling and seek compact representations that summarize it directly on $\SE(2)$. Our representation not only reduces this cost but also allows directional features to be grouped geometrically, based jointly on position and orientation, in a way that is simply not possible when the data is treated as living in $\mathbb{R}^2$.

Gaussian mixture models (GMMs) offer a compact, interpretable model for multi-modal data. They are commonly fit via the celebrated expectation maximization (EM) algorithm. In the Euclidean case, its per-component estimators reduce to the arithmetic mean and sample covariance. On a Lie group such as $\SE(2)$, however, even a single Gaussian component is not canonical. The most geometrically natural candidate is the \emph{Riemannian Gaussian}, with density proportional to $\exp(- \tfrac{1}{2} d(g,\bar g)^2/\sigma^2)$ where $d(g,\bar g)$ is the Riemannian distance associated to the left-invariant Riemannian metric that we will define later. This candidate is computationally intractable: its geodesics and normalizing constant lack closed form, and its Fréchet mean is numerically expensive to compute.
A pragmatic alternative, underlying most prior statistical models on Lie groups, is the \emph{logarithmic Gaussian} \cite{chevallier2020bi,labsir2026k} (Also called the ``banana distribution'' in \cite[Eq.23]{long2013banana} when working on $\SE(2)$).
It is obtained by pushing a Euclidean Gaussian on the Lie algebra through the group exponential map. However, its normalizing constant carries a sinc-type Jacobian correction from the rotational component. This correction obstructs closed-form means and gradients, so in practice it is simply dropped under a small-covariance assumption.

We use half-angle coordinates on $\SE(2)$ \cite{smets2021total,bellaard2023analysis} and show that this sinc factor can be absorbed algebraically. The resulting \emph{half-angle Gaussian} admits a normalizing constant given exactly, in closed form, as a function of the covariance. We focus on developing the half-angle mean, for which the bi-invariant mean serves as a good initial approximation that we refine to the exact value. Given this mean, the covariance estimator decouples in closed form. This alternating estimation sacrifices joint optimality at each step, but still guarantees non-decreasing likelihood across EM iterations.

We summarize our contributions as follows:
\begin{enumerate}
    \item We formulate Gaussian mixture models on $\SE(2)$ and design an EM algorithm which alternates optimization of the Lie-group mean and covariance.
    \item We introduce the half-angle Gaussian and derive its normalizing constant in closed form. We develop an iterative refinement procedure for the half-angle mean based on first-order optimality conditions, and in certain cases derive closed-form expressions for both the bi-invariant and half-angle means.
    \item We numerically validate our estimators synthetically, and study their behavior under different metric parameters (varying spatial  anisotropy, stiffness).
    \item We demonstrate applications to the geometric grouping of oriented structures in images and to connected-component analysis.
\end{enumerate}

\section{Preliminaries}

\subsubsection{Roto-translation Group.}
Let \(G = \SE(2) = \bbR^2 \rtimes \SO(2)\).
We identify elements \(g \in G\) with \(g \equiv (x,y,\theta) \in \bbR^2 \times \bbR/(2\pi \mathbb{Z})\), via the isomorphism \(\SO(2) \cong \bbR/(2\pi\mathbb{Z}) \cong [-\pi, \pi)\).
For \(g_1=(x_1, y_1, \theta_1)\), \(g_2 = (x_2, y_2, \theta_2) \in \SE(2)\) we have the group product
\begin{equation} \label{eq:group_product}
    g_2 g_1 := (
        x_2 + x_1 \cos \theta_2 - y_1 \sin \theta_2,
        y_2 + x_1 \sin \theta_2 + y_1 \cos \theta_2,
        \theta_2 + \theta_1 \text{ mod } 2\pi
        ),
\end{equation}
and unit element \(e = (0,0,0)\).
A standard basis for Lie algebra $\mathfrak{g}=\mathfrak{se}(2)$ is
$A_1 = \pd_x|_e,\ A_2 = \pd_y|_e,\ A_3 = \pd_\theta|_e$,
with
$[A_1, A_3] = -A_2$ and $[A_2, A_3] = A_1$.
This generates the basis of left-invariant vector fields (with $\left.\mathcal{A}_{i}\right|_g=(L_g)_*A_i$):
\begin{equation} \label{eq:invariant_frame}
    \cA_{1} = \cos \theta\ \pd_x + \sin \theta\ \pd_y,\
    \cA_{2} = -\sin \theta\ \pd_x + \cos \theta\ \pd_y, \textrm{ and } \cA_{3} = \pd_{\theta},
\end{equation}
with corresponding dual frame:
\begin{equation} \label{eq:dual_invariant_frame}
    \omega^1 =  \cos \theta\ \dif x + \sin \theta\ \dif y,\
    \omega^2 = -\sin \theta\ \dif x  +\cos \theta\ \dif y, \textrm{ and }
    \omega^3 = \dif \theta.
\end{equation}
The (volume form associated to the) left-invariant Haar measure equals:
\begin{equation} \label{eq:volume_form}
   \mathrm{vol}
   = \omega^1 \wedge \omega^2 \wedge \omega^3
   = \dif x \wedge \dif y \wedge \dif \theta
\end{equation}
The exponential map $\exp(c^1 A_1 + c^2 A_2 + c^3 A_3) = (x,y,\theta) \in \SE(2)$ is given by:
\begin{equation} \label{eq:exp}
\begin{split}
    x = \left(c^1 \cos \tfrac{c^3}{2} \!-\! c^2 \sin \tfrac{c^3}{2} \right)S,\
    y = \left(c^1 \sin \tfrac{c^3}{2} \!+\! c^2 \cos \tfrac{c^3}{2} \right)S,\
    \theta = c^3 \textrm{ mod }2\pi.
\end{split}
\end{equation}
with $S=\sinc \tfrac{c^3}{2}$, and the logarithm:
$\log (x,y,\theta) = c^1 A_1 + c^2 A_2 + c^3 A_3 \in \mathfrak{g}$:
\begin{equation} \label{eq:logarithm_coordinates}
\begin{split}
    c^1 = (x \cos \tfrac{\theta}{2} + y \sin \tfrac{\theta}{2})/\sinc \tfrac{\theta}{2} ,\
    c^2 = (-x \sin \tfrac{\theta}{2} + y \cos \tfrac{\theta}{2}) / \sinc \tfrac{\theta}{2},\
    c^3 = \theta,
\end{split}
\end{equation}
Consider the left-invariant metric tensor field $\cG := \textstyle \sum_{i,j=1}^{3} g_{i j} \ \omega^i \otimes \omega^i$, with $g_{i j}$ forming a SPD matrix, and we write $d=d_{\mathcal{G}}$ for the corresponding Riemannian distance.
If $g_{i j}$ is diagonal, define the \emph{spatial anisotropy} $\zeta^2 = \max\{g_{11},g_{22}\}/\min\{g_{11},g_{22}\}$ and \emph{stiffness} $\phi=g_{33}/\min\{g_{11},g_{22}\}$.

\subsubsection{Half-Angle Distance.}
Define the half-angle coordinates \(b^i\):
\begin{equation} \label{eq:half_angle_coordinates}
    b^1 = x \cos \tfrac{\theta}{2} + y \sin \tfrac{\theta}{2}, \
    b^2 = -x \sin \tfrac{\theta}{2} + y \cos \tfrac{\theta}{2}, \
    b^3 = \theta.
\end{equation}
Define the half-angle distance approximation \cite{bellaard2023analysis} $\rho_b^2(g) := \textstyle \sum_{i, j=1}^3 g_{i j} b^i b^j$.
If $g_{i j}$ is diagonal, one has $\frac{1}{\zeta} d \leq \rho_b \leq \zeta d$, cf.~\cite{bellaard2023analysis}.
I.e., $\rho_b$ is a good approximate of $d$ if the spatial anisotropy is low.
The half-angle distance has the same symmetries as the Riemannian distance \cite{bellaard2023analysis}. Note that $c^k=b^k/S$, $k=1,2$ and $c^3=b^3$.

\subsubsection{Gaussian Mixture Models.}

A Gaussian mixture model (GMM) is a probabilistic model that represents a distribution as a convex combination of $K$ Gaussians.
The mixture density takes the form $ p(x \mid \Theta) = \textstyle \sum_{k=1}^K \pi_k \, \mathcal{N}(x \mid \mu_k, \Sigma_k)$, where $\pi_k > 0$ are the mixture weights satisfying $\sum_k \pi_k = 1$, and $\mathcal{N}(\cdot \mid \mu_k, \Sigma_k)$ denotes a Gaussian density with mean $\mu_k$ and covariance $\Sigma_k$.
Here $\Theta$ is denotes all model parameters: the mixture weights, the means and the covariances.

\subsubsection{Expectation Maximization.}

Observed data $X$, latent variables $Z$, model parameters $\Theta$.
Given $p(X \mid Z, \Theta)$ and $P(Z \mid \Theta)$ we aim to maximize the likelihood $L(\Theta \mid X) = p(X \mid \Theta) = \int p(X \mid Z, \Theta) \, p(Z \mid \Theta)\, {\rm d} Z$ via the auxiliary objective:
\begin{equation}
    Q(\Theta \mid \Theta^{(t)}) := \bbE_{Z \sim p(\cdot \mid X, \Theta^{(t)}) } \left[ \log p(X, Z \mid \Theta) \right]
\end{equation}
For any $\Theta^{(t)}$, every improvement to $Q(\Theta \mid \Theta^{(t)})$ implies an improvement in $L(\Theta \mid X)$, which is the actual objective.
This implies a straightforward algorithm:
\begin{equation}
    \Theta^{(t+1)} = \argmax_\Theta Q(\Theta \mid \Theta^{(t)}).
\end{equation}

\subsubsection{Fr\'{e}chet Mean}

The \emph{Fr\'{e}chet mean} $\mu_{\mathcal{G}}$ of a collection of points $p_i \in M$ on a Riemannian manifold $(M,\mathcal{G})$ is defined as $\mu_{\mathcal{G}} = \argmin \tfrac{1}{n} \textstyle \sum_{i=1}^n d_{\mathcal{G}}(\mu, p_i)^2$, where $d_{\mathcal{G}}$ is the Riemannian distance induced by the metric $\mathcal{G}$.
Taking the Riemannian gradient one directly find the first-order optimality condition known as the \emph{Riemannian barycentric equation}
\begin{equation} \label{eq:Frechet}
    0 = \tfrac{1}{n} \textstyle  \sum_{i=1}^n \log^\mathcal{G}_{\mu}(p_i),
\end{equation}
where $\log^\mathcal{G}_{\mu}$ is the Riemannian logarithm centered at $\mu$.

\subsubsection{Bi-invariant Mean.}

The \emph{bi-invariant mean} \cite{arsigny2006bi,pennec2012exponential} is a natural metric-indepen\-dent mean defined on Lie groups $G$.
Given a collection of group elements $g_i \in G$ the bi-invariant mean $\mu$ is the solution of the \emph{Lie group barycentric equation}
\begin{equation} \label{eq:bi_invariant_mean}
    0 = \tfrac{1}{n} \textstyle  \sum_{i=1}^n \log(\mu^{-1}g_i),
\end{equation}
where $\log$ is the Lie group logarithm. I.e. the point $\mu \in G$ where the velocities of exp curves from $\mu$ to all $g_i$ add up to zero.
The mean is bi-invariant in the sense that taking the mean of a collection of group elements commutes with left and right translations \cite[Thm.7.11]{pennec2012exponential}.
It can be computed iteratively via the Lie-group Karcher iteration \cite[Thm.7.10]{pennec2012exponential}
\begin{equation} \label{eq:karcher-lie}
    \mu_{k+1} = \mu_k \exp\!\left(\tfrac1n \textstyle \sum_{i=1}^n \log(\mu_k^{-1}g_i)\right),
\end{equation}
where $\exp$ is the Lie group exponential. On $G=\SE(2)$ there is no bi-invariant metric, thereby exp curves and geodesics differ, so (\ref{eq:Frechet}) and (\ref{eq:bi_invariant_mean}) differ, so the Fr\'{e}chet mean and bi-invariant mean differ on $SE(2)$.

\section{EM for GMMs on SE(2)} \label{sec:em_for_gmms_on_se2}

Consider a mixture of Gaussian-like distributions on $\SE(2)$ of the general form:
\begin{equation}
    \cN(g \mid \mu, \Sigma) = \tfrac{1}{N_\Sigma} \exp \left( - \tfrac{1}{2} \mathrm{dist}_\Sigma(\mu, g)^2 \right),
\end{equation}
where $\Sigma$ is a SPD matrix setting the shape of the Gaussian, $\mathrm{dist}_\Sigma$ is a Mahalanobis distance-like function on $\SE(2)$ depending on the covariance, and $N_\Sigma$ a normalization constant such that the density is normalized %
w.r.t. measure \eqref{eq:volume_form}.

Consider observed data $g_i \in \SE(2)$.
Working out the auxiliary objective of the EM algorithm in this case we find:
\begin{equation}
    Q(\Theta \mid \Theta^{(t)}) = \textstyle \sum_{i,k} r^{(t)}_{k i} \left( \log \pi_k - \log(N_{\Sigma_k}) - \frac{1}{2} \textrm{dist}_{\Sigma_k}(\mu_k, g_i)^2 \right)
\end{equation}
where the responsibilities $r^{(t)}_{k i}$ are as usual:
\begin{equation} \label{eq:responsibilities}
    r^{(t)}_{k i} = (\pi^{(t)}_k \, \mathcal{N}(g_i \mid \mu^{(t)}_k, \Sigma^{(t)}_k)) /
    (\textstyle \sum_{j=1}^K \pi^{(t)}_j \, \mathcal{N}(g_i \mid \mu^{(t)}_j, \Sigma^{(t)}_j))
\end{equation}

We want to maximize the auxiliary objective.
We proceed in three steps, each increasing the auxiliary objective:
\begin{enumerate}
    \item
    \textbf{Mixture Weights}.
    As in the Euclidean case, optimizing for the mixture weights $\pi_k$ is completely decoupled from $\mu_k$ and $\Sigma_k$:
    \begin{equation} \label{eq:mixture_weights_update}
        \bm{\pi}^{(t+1)} = \argmax_{\pi_1 + \dots + \pi_k = 1} \textstyle \sum_{i, k} r^{(t)}_{k i} \log \pi_k
        \quad \Rightarrow \quad \pi_k^{(t+1)} = \tfrac{1}{n} \textstyle \sum_{i=1}^n r^{(t)}_{ki}.
    \end{equation}

    \item
    \textbf{Means}.
    In contrast to the Euclidean situation, optimizing for the means $\mu_k$ does not decouple from the covariances $\Sigma_k$.
    We resort to optimizing the means $\mu_k$ with respect to the previous covariances $\Sigma_k^{(t)}$.
    That is, for every mean $\mu_k$ we need to minimize a weighted Fréchet-like variance on $\SE(2)$:
    \begin{equation} \label{eq:means_update}
        \mu_k^{(t+1)} = \argmin_{\mu} \tfrac{1}{2} \textstyle \sum_i r^{(t)}_{k i}  \textrm{dist}_{\Sigma^{(t)}_k}(\mu, g_i)^2.
    \end{equation}
    Again, in contrast to the Euclidean case, we can not expect to find a closed form formula for the minimizer of this Fréchet variance.

    \item
    \textbf{Covariances}.
    Once we have the new means $\mu_k^{(t+1)}$, we optimize for the covariances $\Sigma_k$ with respect to them (for  $k=1\dots K$):
    \begin{equation} \label{eq:covariances_update}
        \Sigma_k^{(t+1)} = \argmin_{\Sigma} \textstyle \sum \limits_{i=1}^n r^{(t)}_{k i} \left( \log(N_{\Sigma}) + \tfrac{1}{2} \textrm{dist}_{\Sigma}(\mu_k^{(t+1)}, g)^2 \right).
    \end{equation}
\end{enumerate}

\subsection{Half-Angle Gaussian Mixture Model}

Ideally, when computation time is not an issue, one could
create Gaussian mixture models with
Gaussians using the exact Riemannian distance $d_{\mathcal{G}}$ associated to the Riemannian metric tensor field $\mathcal{G}$.
However, as its %
computation \cite{bekkers2017retinal}
is demanding we suggest an alternative model that is easier to analyze and quicker to implement. In the exact Riemannian case the variance minimizer is the Fr\'{e}chet mean $\mu_\mathcal{G}$
and by (\ref{eq:Frechet}) it is the point where all velocities of Riemannian geodesics connecting $\mu_{\mathcal{G}}$ to $g_i$ add up to $0$. Replacing the Riemannian $\log^{\mathcal{G}}$ by the Lie group $\log$, yields the bi-invariant mean \cite{pennec2012exponential} satisfying (\ref{eq:bi_invariant_mean}).

A modification of this bi-invariant mean is its half angle modification given by $\sum_{i=1}^n b(\mu^{-1}g_i)=0$, but on $\SE(2)$ we rather refine this to a \emph{formal minimizer of the half angle model} as we explain and solve next.
\begin{definition}[Half-Angle Gaussian] \label{def:half_angle_gaussian}
    We define the \emph{half-angle Gaussian} on $\SE(2)$ as the density
    \begin{equation} \label{eq:half_angle_gaussian}
        \cN(g \mid \mu, \Sigma) = \frac{1}{\sqrt{ (2 \pi)^{3} \det \Sigma}} \exp \left(- \tfrac{1}{2} b(\mu^{-1} g)^\top \Sigma^{-1} b(\mu^{-1} g)  \right)
    \end{equation}
\end{definition}

\begin{lemma}
    \mbox{The half-angle Gaussian \eqref{eq:half_angle_gaussian} is normalized w.r.t. %
    the Haar measure~\eqref{eq:volume_form}.
    }
\end{lemma}
\begin{proof}
    By left-invariance of the Haar measure, we only need to check the case $\mu=e$.
    Then, one can check using \eqref{eq:half_angle_coordinates} that the Haar measure can be equivalently written as $\mathrm{vol}  = \dif b^1 \wedge \dif b^2 \wedge \dif b^3$.
    Thus,via change of variables:
    \begin{equation}
    \begin{split}
        \int_{\SE(2)} \exp \left(- \tfrac{1}{2} b(g)^\top \Sigma^{-1} b(g)  \right) \dif g
        &= \int_{\bbR^3} \exp \left(- \tfrac{1}{2} b^\top \Sigma^{-1} b  \right) \dif b^1 \dif b^2 \dif b^3,
    \end{split}
    \end{equation}
    producing a classic Gaussian integral, yielding standard value to be $\sqrt{ (2 \pi)^{3} \det \Sigma}$.
\end{proof}

Let us work out the EM algorithm for the half-angle Gaussian.
Essentially, we simply substitute $N_\Sigma = \sqrt{ (2 \pi)^{3} \det \Sigma}$ and $\textrm{dist}_{\Sigma}(\mu, g)^2 = b(\mu^{-1} g)^\top \Sigma^{-1} b(\mu^{-1} g)$ into the general expressions we have seen in Section \ref{sec:em_for_gmms_on_se2}.

Computing the responsibilities \eqref{eq:responsibilities} is no problem, we can directly evaluate the densities.
The mixture weights \eqref{eq:mixture_weights_update} are direct functions of the responsibilities, so no issues here.
To find the means \eqref{eq:means_update} we
minimize variances of the form:
\begin{equation}
    \Psi(\mu) = \textstyle\sum_{i=1}^n a_{i} b_i^\top \Sigma^{-1} b_i, \text{ with } b_i := b(\mu^{-1} g_i)
\end{equation}
where $a_i$ are some positive weights.
We call this a \emph{half-angle variance}, and its minimizers \emph{half-angle means}.
To find the covariances \eqref{eq:covariances_update} we need to minimize:
\begin{equation}
    \Psi(\Sigma) = \textstyle \sum \limits_{i=1}^n a_i \left( \log \det(\Sigma) +  b_i^\top \Sigma^{-1} b_i \right) \text{ with } b_i := b(\mu^{-1} g_i)
\end{equation}
where $a_i$ are some positive weights and $\mu$ a known mean.
Akin to the Euclidean situation (and this is a specific advantage to our half angle coordinates!) one has a closed-form formula for the optimal covariance:
\begin{equation}
    \Sigma^* = \left( \textstyle \sum_{i=1}^n a_i
    b_i^\top b_i \right) / \left(\textstyle \sum_{i=1}^n a_i \right).
\end{equation}
In conclusion, applying the EM algorithm to a mixture of half-angle Gaussians is straightforward, except for the step where we need to minimize half-angle variances.
In other words, we need a way to efficiently find half-angle means.

\begin{figure}[t]
    \centering
    \includegraphics[width=\textwidth]{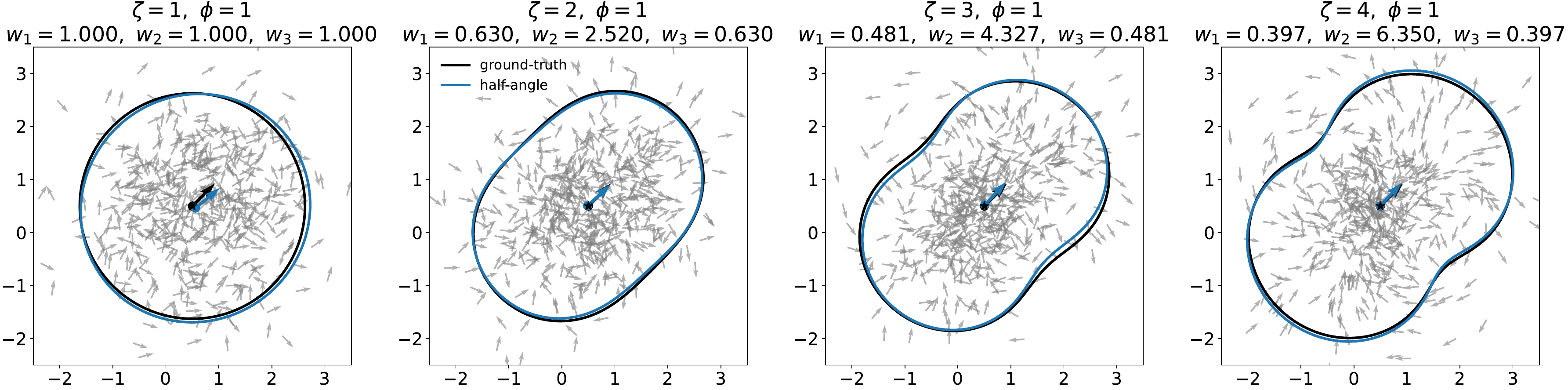}
    \caption{Samples from half-angle Gaussians on $SE(2)$ for increasing spatial
    anisotropy $\zeta$ at fixed \emph{stiffness} $\phi = w_3 / w_1 = 1$. Contours
    enclose the 90~\% marginal-mass region after max-projecting the
    position-orientation density onto $\mathbb{R}^2$. The half-angle estimate tracks the
    ground truth for all anisotropies, validating Thm.~\ref{cor:refinement} and refinement~\eqref{eq:refine-spatial}.}
    \label{fig:sampling}
\end{figure}

\subsection{Analysis and Derivation of the Half-Angle Mean (HAM)}

Next we show that the half-angle mean is controlled by the velocities $b_i := b(\mu^{-1} g_i)$ of all connecting curves departing from $\mu$, but unlike the bi-invariant mean, these velocities do not need to add up to 0.
\begin{lemma}{\rm\textbf{ (HAM expressed in the velocities)}} \
    Let $\{g_i\}_{i=1}^n \subset \SE(2)$. Let $\Psi(\mu) := \textstyle\sum_{i=1}^n a_{i} b_i^\top \Sigma^{-1} b_i$ be the half-angle variance %
    with $\Sigma^{-1} = \mathrm{diag}(w_1, w_2, w_3)$.
    Its 1st-order optimality equations are:
    \begin{equation} \label{eq:half_angle_optimality}
        \left\{
        \begin{array}{l}
        \sum_{i=1}^n a_i(w_1 b_i^1 \cos \frac{b_i^3}{2} - w_2 b_i^2 \sin \frac{b_i^3}{2})=0, \\
        \sum_{i=1}^n a_i(w_1  b_i^1 \sin \frac{b_i^3}{2} + w_2 b_i^2 \cos \frac{b_i^3}{2})=0,   \\
        \sum_{i=1}^n a_i(w_3 b_i^3 + \tfrac{1}{2} (w_2-w_1)\, b_i^1 b_i^2) = 0.
        \end{array}
        \right.
    \end{equation}
\end{lemma}

\begin{proof}
    We simplify the situation to $n=1$ and $a_1 = 1$, the general case follows by linearity.
    That is, consider $\Psi(\mu) := w_1 |b_1^1|^2 + w_2 |b_1^2|^2 + w_3 |b_1^3|^2$.
    Now consider the variations $\mu \mapsto \mu e^{t A_j}$.
    First-order optimality demands that $\frac{\dif}{\dif t} \Psi(\mu e^{t A_j}) = 0$ for $j = 1, 2, 3$.
    Working this out gives the equations
    $0 = w_1 b_1^1 \cos \tfrac{b_1^3}{2} - w_2 b_1^2 \sin \tfrac{b_1^3}{2}$,
    $0 = w_1 b_1^1 \sin \tfrac{b_1^3}{2} + w_2 b_1^2 \cos \tfrac{b_1^3}{2}$, and
    $0 = w_3 b_1^3 + \tfrac{1}{2} (w_2-w_1)\, b_1^1 b_1^2$.
    \qed
\end{proof}

Plugging in the formulas of the velocities $b_i := b(\mu^{-1} g_i)$ we find
\begin{theorem}{\rm \textbf{(First order optimality for HAM)}} \label{cor:refinement} \
 Let $\{g_i=(x_i,y_i,\theta_i)\}_{i=1}^n \subset \SE(2)$.
    Write $g = (x, y, \theta)$ and $\mu = (\mu^1, \mu^2, \mu^3)$ and define $z = x + i y$ and $z_\mu = \mu^1 + i \mu^2$. Then the 1st order optimality conditions
   \eqref{eq:half_angle_optimality} take the form:
    \begin{equation} \label{eq:half_angle_optimality_complex}
    \left\{
    \begin{array}{l}
        \sum \limits_{j=1}^n (z_j -z_{\mu})+ (\overline{z}_j-\overline{z}_{\mu}) \frac{w_1-w_2}{w_1+w_2}e^{i(\theta_j+\mu^3)} =0,\\
        \sum \limits_{j=1}^n (\theta_j-\mu^3)
        + \frac{w_2-w_1}{4 w_3} \mathrm{Im}\left((z_i-z_{\mu})^2 e^{-i (\theta_j+\mu^3)} \right)=0.
    \end{array}
    \right.
    \end{equation}
\end{theorem}
\begin{proof}
One has $b^1\!+\! i b^2 \!=\! e^{-i\frac{\theta+\mu^3}{2}}(z \!-\! z_{\mu})$, $b^3 = \theta - \mu^3$.
    Thereby \eqref{eq:half_angle_optimality} gives (\ref{eq:half_angle_optimality_complex}). \qed
\end{proof}
The above theorem enables a refinement from the Euclidean mean or bi-invariant mean to the half angle mean as we will explain later in the experimental section.

Theoretically we can analyze the similarity and difference when $n=2$.
\begin{theorem} {\rm \textbf{(Exact HAM)}}\label{th:samemean} Let $g_1,g_2 \in \SE(2)$.
Their bi-invariant mean equals \begin{equation}\label{binvm_2elts}
\begin{split}
    \mu
    = g_1 \exp (\tfrac{1}{2} \log(g_1^{-1} g_2)){\small = \frac{1}{2}\begin{bmatrix}
         \left(x_1 + x_2 \right) +  (y_2 - y_1) \tan \left(\frac{\theta_2-\theta_1}{4}\right)\\
         \left(y_1 + y_2 \right) - (x_2 - x_1) \tan \left(\frac{\theta_2-\theta_1}{4}\right)\\
         (\theta_1+\theta_2)
    \end{bmatrix}
    }
\end{split}
\end{equation}
If $g_1=e$ and $g_{2}=(x,y,\theta)$ with $0\leq \theta \leq \pi$ the half-angle mean equals
\begin{equation}\label{mu}
\mu=
\frac{1}{2} \left[
\begin{array}{c}
\frac{(-2 + A^2) x +
 A (x \cos \frac{\theta}{2} + A x \cos(\theta) -
    x \cos \frac{3\theta}{2}+
    y (\sin \frac{\theta}{2} + A \sin(\theta) - \sin \frac{3\theta}{2}))}{-2+ A^{2}(1+\cos \frac{\theta}{2})}\\
 \frac{(-2 + A^2) y
 +
 A(-y\cos\frac{\theta}{2} + y \cos \frac{3 \theta}{2} +
   \cos(\theta) (A y - 2x\sin \frac{\theta}{2} - A x \sin \theta))
  }{-2+ A^{2}(1+\cos \frac{\theta}{2})}\\
\theta
\end{array}
\right],
\end{equation}
where $A=\frac{w_1-w_2}{w_1+w_2}$ is the spatial fractional anisotropy.
The bi-invariant and half-angle mean conditionally coincide in the sub-Riemannian setting, that is
\begin{itemize}
\item If $w_{1}/w_{2} \to 0$ and $g_{2}$ is co-circular to $g_1$ (i.e. $b^{2}(g_{1}^{-1}g_{2})=0$),
\item If $w_{2}/w_{1} \to 0$ and $g_{2}$ is co-radial to $g_1$, (i.e. $b^{1}(g_{1}^{-1}g_{2})=0$)
\end{itemize}
The half angle mean equals the bi-invariant mean if $w_1=w_2$ and $\theta_1=\theta_2$.
\end{theorem}
\begin{proof}
Eq.~(\ref{binvm_2elts}) directly follows by (\ref{eq:exp}) and (\ref{eq:logarithm_coordinates}).
Eq.~(\ref{mu}) follows by direct computations from (\ref{eq:half_angle_optimality_complex}) after setting $g_1=e=(0,0,0)$ and $g_2=(x,y,\theta)$ and $n=2$ in (\ref{eq:half_angle_optimality_complex}).
In the sub-Riemannian case $w_1/w_2 \to 0 \Rightarrow A \to -1$ %
the half-angle mean between
$(0,0,0)$ and $(x, y, \theta)$, $\theta\geq 0$, reduces to:
\begin{equation} \label{halfanglemean_2elts}
    \mu
    ={\small
    \frac{1}{2}
     \begin{bmatrix}
     x-y \cot\left(\frac{\theta}{4}\right)   \\
      y- x \tan \left(\frac{\theta}{4}\right) \\
      \theta
    \end{bmatrix}+
    \begin{bmatrix}
        \ \, \, b^{1}(x,y,\theta)\\
        -b^{2}(x,y,\theta)\\
      0
    \end{bmatrix}}.
\end{equation}
Thereby $\mu^{1}=\frac{1}{2}(x-y \cot(\frac{\theta}{4}))+b^{1}(x,y,\theta)=  \frac{x}{2}+ \frac{y}{2} \tan(\frac{\theta}{4}) - b^{2}(x,y,\theta)\cot(\frac{\theta}{2}) $ and
$\mu^2=\frac{y}{2}-\frac{x}{2} \tan(\frac{\theta}{4})-b^{2}(x,y,\theta)$ and $\mu^3=\frac{\theta}{2}$ indeed producing (\ref{binvm_2elts}) under the condition $b^{2}(x,y,\theta)=0$.
The case $w_2/w_1 \to 0 \Rightarrow A \to 1$ follows tangentially.
\mbox{If $w_1=w_2, \theta_1=\theta_2 \Rightarrow A=0$ and both means are $\mu=\frac{1}{2}(x_1\!+\!x_2,y_1\!+\!y_2,\theta_1\!+\!\theta_2)$.  $\hfill \Box$}
\end{proof}
\begin{figure}[t]
    \centering
    \includegraphics[width=\textwidth]{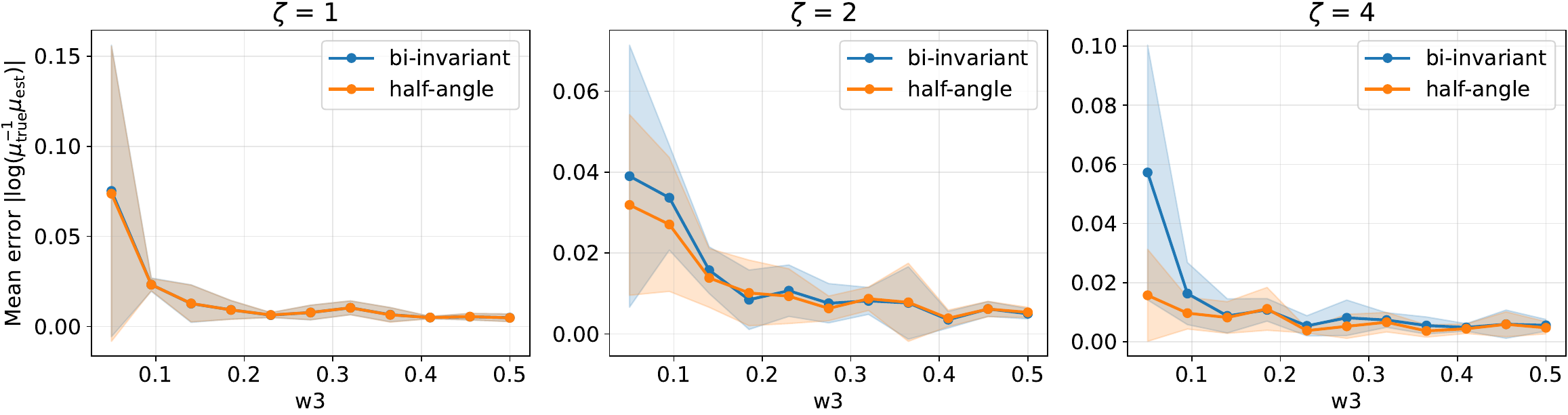}
    \caption{We sample from a half-angle Gaussian $\mu_\mathrm{true},\Sigma = \diag(1,\zeta^2,w_3)$ and estimate the mean $\mu_\mathrm{est}$ using our method \eqref{eq:refine-spatial}. The plot shows the estimation error of the bi-invariant and half-angle means vs.\ $w_3$, for increasing spatial anisotropy $\zeta$. N=1000, 5 repeats; shaded bands show std.\ across repeats. Both errors decrease and converge as $w_3$ grows, consistent with the vanishing bi-invariant bias in this limit; the initial gap at small $w_3$ widens with $\zeta$.}
    \label{fig:error}
\end{figure}

\subsection{Numerical Estimation of the Half-Angle Mean \label{sec:numerical-algorithm}}%

Starting from $\mu^{(0)} = \mu_{\mathrm{binv}} = (z_{\mu,0},\mu^3_0)$, we refine towards the half-angle mean by alternating updates derived from the optimality conditions of Theorem~\ref{cor:refinement}, with $\gamma := \frac{w_1-w_2}{w_1+w_2}$ and $\delta := \frac{w_2-w_1}{4w_3}$. For $N=0,1,2,\dots$, the \emph{spatial step} fixes $\mu^3_N$ and, with $\phi_{k,N} := \theta_k+\mu^3_N$, solves
\begin{equation} %
\frac1n\sum_{k=1}^n M(\phi_{k,N})\begin{pmatrix}x_k-\mu^1_{N+1}\\ y_k-\mu^2_{N+1}\end{pmatrix} = 0,
\
M(\phi):=\begin{pmatrix}1+\gamma\cos\phi & \gamma\sin\phi\\ \gamma\sin\phi & 1-\gamma\cos\phi\end{pmatrix}
\label{eq:refine-spatial}
\end{equation}
for $z_{\mu,N+1}=\mu^1_{N+1}+i\mu^2_{N+1}$. The \emph{angular step} then fixes
$z_{\mu,N+1}$ and finds $\mu^3_{N+1}\in(-\pi,\pi]$ as the root nearest $\mu^3_N$
of $\sum\nolimits_{k} \operatorname{wrap}(\theta_k-\mu^3) + \delta\,
\operatorname{Im}\!\big(\sum\nolimits_{k} (z_k-z_{\mu,N+1})^2
e^{-i(\theta_k+\mu^3)}\big) = 0$, using a 1D root finder.
\Cref{fig:error} isolates the two regimes in which the refinement matters.
\begin{figure}[t]
    \centering
    \includegraphics[width=\textwidth]{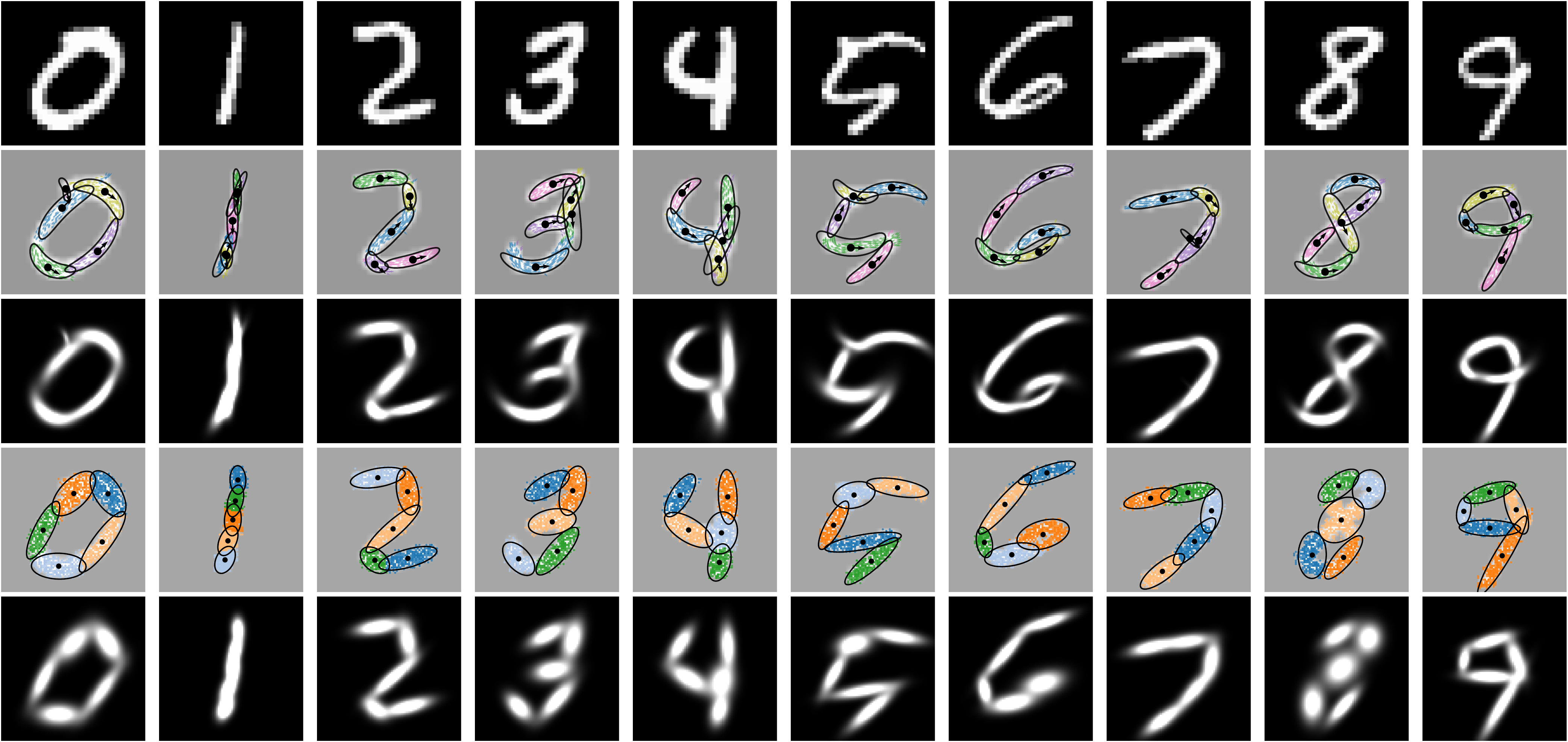}
    \caption{SE(2) vs.\ $\mathbb{R}^2$ GMM fits on MNIST, $K=5$. \textit{Top to
bottom:} original images; SE(2) components on the orientation field (Riemannian balls for
spatial covariance, arrows for mean orientation); SE(2) reconstruction
marginalised over orientation; $\mathbb{R}^2$ components with covariance
ellipses; $\mathbb{R}^2$ reconstruction. At matched budgets the SE(2) components
align with local stroke direction and reconstruct more sharply, while the
$\mathbb{R}^2$ components blur across curves and intersections.}
    \label{fig:mnist_se2_vs_r2}
\end{figure}
Increasing the spatial anisotropy $\zeta$ drives the half-angle mean away from
the bi-invariant mean, as predicted by \Cref{th:samemean}: the two estimators are
indistinguishable at $\zeta=1$, while at $\zeta=4$ the refinement yields a
markedly lower error at small $w_3$. Increasing $w_3$ acts in the opposite
direction: the coupling $\delta=\frac{w_2-w_1}{4w_3}$ vanishes as
$w_3\to\infty$, so the angular step decouples from the spatial one and both
estimators converge, irrespective of $\zeta$.

\section{Experiments}

\begin{wraptable}{tr}{4.0cm}
    \vspace{-\baselineskip}
    \centering
    \setlength{\abovecaptionskip}{3pt}
    \begin{tabular}{c|c|c}
        $K$ & $\mathbb{R}^2$ & $\SE(2)$ \\
        \hline
         4 & $\mathbf{2.42}_{\,\pm 0.05}$ & $2.73_{\,\pm 0.19}$ \\
         8 & $1.51_{\,\pm 0.19}$ & $\mathbf{1.34}_{\,\pm 0.15}$ \\
        12 & $1.60_{\,\pm 0.13}$ & $\mathbf{1.36}_{\,\pm 0.19}$ \\
        16 & $1.83_{\,\pm 0.16}$ & $\mathbf{1.39}_{\,\pm 0.20}$ \\
        20 & $1.81_{\,\pm 0.10}$ & $\mathbf{1.29}_{\,\pm 0.15}$ \\
        24 & $2.04_{\,\pm 0.30}$ & $\mathbf{1.29}_{\,\pm 0.15}$ \\
    \end{tabular}
    \caption{MNIST test error (\%), mean $\pm$ std over 10 runs.}
    \label{tab:mnist_accuracy}
    \vspace{-\baselineskip}
\end{wraptable}

\begin{figure}[t]
    \centering
    \includegraphics[width=\textwidth]{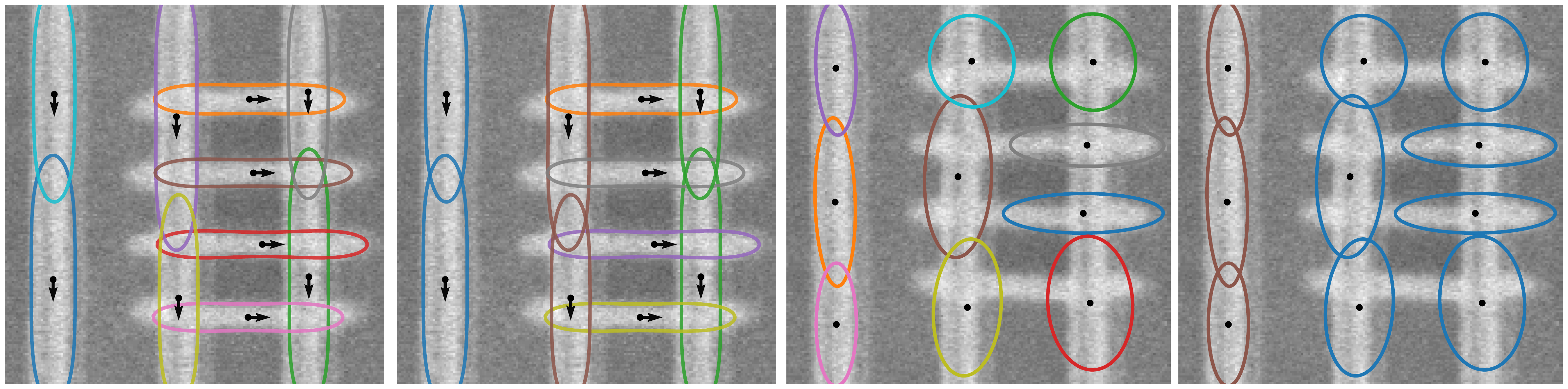}
    \caption{SE(2) vs.\ $\mathbb{R}^2$ Connected Component estimation from GMM fits on a Scanning Electron Microscope (SEM) image of a transistor,
    $K=10$.
    \textit{From left to right:} $\SE(2)$ components on the orientation field (spatially projected Riemannian balls for
    spatial covariance, arrows for mean orientation);
    $\SE(2)$ components grouped with a fast connected component estimation in $\SE(2)$. Components belonging to the same connected component are shown in the same color; $\mathbb{R}^2$ components with covariance
    ellipses;
    $\mathbb{R}^2$ connected components.
    The overlapping FinFET structures are correctly separated into distinct connected components in $\SE(2)$, whereas in $\mathbb{R}^2$ structures are merged.}
    \label{fig:connected_comp}
\end{figure}

\textbf{Image classification with equivariant latent representations:}
We construct \emph{equivariant} latent representations for images, using MNIST as a
test-bed for handwritten strokes. For each image, we fit a mixture of $K$
concentrated Gaussians twice: in $\mathbb{R}^2$, to samples drawn uniformly from
the binarised image, and in $\SE(2)$, to samples from the lifted cost function
derived from its orientation score \cite{vandenbergJMIV2023}. The resulting means
and covariances are the latent reps.

Each code is a point cloud with one node per component, carrying its log mixture weight and a covariance descriptor. We
classify these with a PONITA-style message-passing network \cite{bekkers2024fast}, in which messages are conditioned on the invariant attributes of a point pair — the relative position in $\mathbb{R}^2$, the relative pose $g_i^{-1}g_j$ in
$\SE(2)$ — and pooled permutation-invariantly.

The $\SE(2)$ code yields a  consistent gain across $K$. The mechanism
is visible in the fits: where strokes cross, a planar mixture must absorb both
branches into a single component whose orientation belongs to neither,
discarding the directional structure. The half-angle $\SE(2)$ mixture instead separates the branches by orientation and retains it, most clearly for the digits $6$, $8$ and $9$.

\textbf{Fast Connected Component Estimation in $\SE(2)$:}
The computational complexity of a discrete connected component algorithm in $\SE(2)$ increases with finer angular discretizations.
Especially for large datasets encountered in, for example, semiconductor metrology applications, such as the analysis of Scanning Electron Microscope (SEM) images of Fin Field-Effect Transistors (FinFETs), see Fig.~\ref{fig:connected_comp}.
To reduce this complexity, we fit a mixture of $K$ Gaussian distributions in $\SE(2)$.
Connected components are estimated using the Mahalanobis distance associated with the $i$-th Gaussian $\mathrm{dist}_{\Sigma_i}( \mu_i, \cdot)$ on $\SE(2)$ based on the half-angle coordinates \eqref{eq:half_angle_coordinates}.
The pairwise Mahalanobis distance matrix $M = (M_{ij})_{i,j=1}^K$ is defined by $M_{ij} = \frac{1}{2}\left(\mathrm{dist}_{\Sigma_i}(\mu_i, \mu_j) + \mathrm{dist}_{\Sigma_j}(\mu_j, \mu_i) \right)
$.
From left to right, Fig.~\ref{fig:connected_comp} shows a mixture of $K=10$ Gaussians fitted to samples drawn uniformly from a binarized orientation score obtained with a line-like structure filter in $\SE(2)$ \cite{vandenbergJMIV2023}.
The second image shows the resulting connected components, indicated by distinct colors, obtained by thresholding the distance matrix $M$ with $\delta=5$.
The third and fourth images illustrate the corresponding procedure in $\mathbb{R}^2$.
Here, samples are drawn uniformly from a binarized SEM image filtered with a line-like structure filter in $\mathbb{R}^2$, and a mixture of $K=10$ Gaussians is fitted in $\mathbb{R}^2$.
We see that the horizontal and vertical structures are not represented well by the fitted Gaussian mixture, and therefore after thresholding the symmetrized Mahalanobis distance matrix in $\mathbb{R}^2$ with $\delta=5$, the vertical and horizontal structures are merged into a single connected component.

\textbf{Conclusion:} \ We have shown the practical advantages of GMMs on $\SE(2)$ over GMM on $\mathbb{R}^2$, cf.~Figs~\ref{fig:teaser},\ref{fig:mnist_se2_vs_r2},\ref{fig:connected_comp}: Overlapping/crossing structures (in artificial, MNIST and SEM images) are better  sparsely represented by Gaussian mixtures via formal statistical expectation optimisation, yielding better classification results on MNIST using our GGMs as statistically underpinned equivariant latent representations, cf.~Table~\ref{tab:mnist_accuracy}.
Theoretically, we have achieved, new exact Euler-Lagrange equations  in Thm \ref{cor:refinement},
and exact solutions to the half angle mean of one pair in Thm~\ref{th:samemean}. In future work, our approach can be theoretically extended to solve the log mean, analyze its difference with the bi-invariant mean, and we will employ it for \emph{statistically underpinned} latents in sparse geometric learning \cite{wessels2025grounding}.

\if\anonymous0
\begin{credits}
    \subsubsection{\ackname}
    The Dutch Research Council (NWO) is gratefully
    acknowledged for financial support via VIC.202.031 (Duits, Geometric learning for Image Analysis \href{https://www.nwo.nl/en/projects/vic202031}{nwo.nl/en/projects/vic202031}).
    The research is partly funded by the DELTAS project ( 24PPS053, TKI-HTSM/240170,  2024-2029) with TU/e and  ASML, within the PPS Innovation scheme ( 23SP014 - Semiconductor Manufacturing Equipment), where we gratefully acknowledge the High Holland Tech organization for financial support.

\end{credits}
\fi
\bibliographystyle{splncs04}
\bibliography{bibliography_ssvm.bib}
\end{document}